\documentclass[10pt,twocolumn,letterpaper]{article}

 \usepackage[pagenumbers]{cvpr} 
\usepackage{enumitem}
\usepackage{colortbl}
\usepackage{arydshln}
\usepackage{graphicx}
\usepackage{multirow}
\definecolor{cvprblue}{rgb}{0.21,0.49,0.74}
\usepackage[pagebackref,breaklinks,colorlinks,allcolors=cvprblue]{hyperref}

\def\confName{CVPR}
\def\confYear{2027}

\title{Reflective Dual-level Memory-augmented Agent for Long Video Comprehension}

\author{
Chulun Zhou\thanks{These authors contributed equally to this work.}\\
The Chinese University of Hong Kong\\
Hong Kong SAR, China\\
{\tt\small clzhou@link.cuhk.edu.hk}
\and
Chunkang Zhang\footnotemark[1]\\
The Chinese University of Hong Kong\\
Hong Kong SAR, China\\
{\tt\small zkang5051@gmail.com}
\and
Xingjie Zhuang\\
Xiamen University\\
Xiamen, Fujian, China\\
{\tt\small zhuangxj@stu.xmu.edu.cn}
\and
Jialong Tang\\
Alibaba Token Hub, Alibaba Group\\
Hangzhou, Zhejiang, China\\
{\tt\small tangjialong.tjl@alibaba-inc.com}
\and
Baosong Yang\\
Alibaba Token Hub, Alibaba Group\\
Hangzhou, Zhejiang, China\\
{\tt\small yangbaosong.ybs@alibaba-inc.com}
\and
Wai Lam\\
The Chinese University of Hong Kong\\
Hong Kong SAR, China\\
{\tt\small wlam@se.cuhk.edu.hk}
}

\begin{document}
\maketitle

\begin{abstract}
Long video comprehension has emerged as a vital frontier in multimodal intelligence, yet existing Large Multimodal Models (LMMs) face severe scalability bottlenecks in high-throughput scenarios with massive concurrent queries. Conventional paradigms redundantly re-encode lengthy visual-audio streams for every incoming request or rely on fragile, fragmented pipelines across disparate models. In this paper, we propose the \textbf{Reflective Memory-Augmented Video Agent (\textsc{ReMAVA})}, an end-to-end framework enabling synergistic visual-audio reasoning within a unified model architecture. \textsc{ReMAVA} introduces a decoupled dual-level memory: an asynchronous recorder pre-builds a query-agnostic persistent memory as a reusable chronological index across queries, while the unified agent maintains a query-specific working memory online to track dynamic reasoning traces and cross-step evidence. By seamlessly toggling between structured memory retrieval and selective fine-grained inspection over raw multimodal streams, \textsc{ReMAVA} effectively resolves the trade-off between perception efficiency and fine-grained localization. To train the agent over extensive temporal horizons, we introduce a \textbf{Proximity-aware Localization Reward} under reinforced learning. Compared to conventional IoU-based reward, our reward provides dense, scale-invariant distance guidance, steering the agent toward precise evidence localization. Extensive experiments across four challenging long video benchmarks demonstrate that \textsc{ReMAVA} consistently outperforms competitive baselines. Further analysis confirms its strong reflective reasoning capability, exhibiting notable robustness against corrupted persistent memories while maintaining superior efficiency-accuracy trade-offs.
\end{abstract}

\section{Introduction}
\label{sec:intro}

Long video comprehension has rapidly emerged as a frontier in multimodal intelligence, underpinning real-world applications such as hour-level live streaming and video-centric question answering. In such high-throughput scenarios, massive concurrent queries may be raised simultaneously across lengthy visual streams. Constrained by limited context windows and prohibitive computational costs, existing Large Multimodal Models (LMMs) face a severe scalability bottleneck. Fundamentally, this computational intractability arises from the conventional query-conditioned paradigm, where heavy visual/audio encoding is redundantly executed over the entire video for every query. For scalable long video understanding, a more computationally viable path is to shift toward a memory-augmented agentic system that decouples query-agnostic background perception from online, query-centric reasoning.

Existing methodologies for long video comprehension broadly fall into two main paradigms, yet they commonly either neglect auditory signals or rely on fragmented pipelines across disparate models, lacking a unified architecture for flexible visual-audio synergy. 
The first paradigm relies on tool-calling workflows to revisit raw videos. One branch iteratively samples frames or crops video intervals on the fly (\emph{e.g.}, LongVT~\cite{DBLP:journals/corr/abs-2511-20785}, VideoTemp-o3~\cite{DBLP:journals/corr/abs-2602-07801}), OmniReasoner~\cite{DBLP:journals/corr/abs-2607-19339}. Since these approaches remain inherently query-conditioned and repeatedly "re-watch" the whole video, they face an irreconcilable dilemma: dense sampling over the full video incurs prohibitive computational overhead and easily exceeds context window limits, whereas sparse sampling risks missing transient pivotal events~\cite{DBLP:conf/nips/Yu0YB23,DBLP:conf/iclr/ZhaoLH0YGWCL25}. Another branch orchestrates disparate external tools (\emph{e.g.}, specialized retrievers, audio transcribers) via text-based planning. However, coordinating heterogeneous, multi-component pipelines introduces high system fragility and cascading errors due to the absence of a unified multimodal architecture.
The second paradigm constructs structured knowledge representations over the timeline or reasoning traces. Several studies (\emph{e.g.}, M3Agent~\cite{DBLP:journals/corr/abs-2508-09736}, WorldMM~\cite{yeo2026worldmm}) construct structured indexes as query-agnostic persistent memories. Yet, their static nature cannot adapt to open-ended user queries whose diagnostic evidence falls outside pre-indexed memories. Recent work (\emph{e.g.}, Video-Mem~\cite{DBLP:journals/corr/abs-2512-04540}, Video-ARM~\cite{DBLP:journals/corr/abs-2512-12360}) attempt to maintain a dynamic working memory, but still fall back on exhaustive video traversals or brittle pipelines coordinating multiple disparate tools or specialized models. Crucially, without a unified architecture that natively processes both visual and acoustic modalities while maintaining memory, current systems struggle to reconcile memory scalability with fine-grained multimodal reasoning.

To overcome these fundamental challenges, we introduce the \textbf{Reflective Memory-Augmented Video Agent (\textsc{ReMAVA})}, an end-to-end framework enabling synergistic visual-audio reasoning within a unified model architecture. \textsc{ReMAVA} is built upon a decoupled dual-level memory framework. First, an asynchronous recorder continuously synthesizes the incoming video into a query-agnostic \emph{persistent memory} of structured textual records, serving as a shared, reusable substrate across massive concurrent requests. In parallel, the agent dynamically maintains a query-specific \emph{working memory} during online reasoning to track transient evidence and historical exploration. Empowered by a unified multimodal backbone, the agent conducts iterative, reflective reasoning—seamlessly toggling between retrieving narrative clues from the persistent memory and selectively inspecting fine-grained visual frames or audio tracks via raw multimodal tools.

Nevertheless, training such an agent to navigate lengthy temporal horizons via reinforcement learning (RL) presents substantial optimization challenges. Conventional temporal grounding rewards typically rely on raw Intersection-over-Union (IoU)~\cite{DBLP:journals/corr/abs-2508-20478,DBLP:journals/corr/abs-2511-20785}, which fails in agentic RL due to severe temporal scale mismatches (\emph{i.e.}, transient ground-truth events vs. coarse inspection clips) and pervasive reward sparsity whenever rollouts miss the target. This renders intra-group rollouts indistinguishable and undermines fine-grained steering in policy optimization. To resolve this, we optimize the agent under trajectory-level Group Relative Policy Optimization (GRPO)~\cite{DBLP:journals/corr/abs-2402-03300,DBLP:journals/corr/abs-2501-12948} using a novel \textbf{Proximity-aware Temporal Localization Reward}. Unlike IoU, our reward provides dense, distance-sensitive guidance that smoothly navigates the agent toward ground-truth timespans while remaining scale-invariant across videos of arbitrary lengths. Furthermore, it also incorporates exploration penalties to suppress speculative over-inspection, robustly driving the agent toward exhaustive evidence localization with minimal redundant footprint.

We conduct extensive experiments on several challenging long video understanding tasks. The results show that \textsc{ReMAVA} achieves significant improvements over competitive baseline methods. Deeper analysis demonstrate that our agent is endowed with strong reflective reasoning capability so that it exhibits more robustness to the varying qualities of query-agnostic external persistent memory.

\section{Related Work}
\paragraph{Long Video Understanding with Tool Calling.}

Recently, long-video LMMs such as Gemini~2.5~\cite{DBLP:journals/corr/abs-2507-06261} and Qwen3-VL~\cite{DBLP:journals/corr/abs-2511-21631} can already process hour-scale video, yet visual tokens still scale with duration, frame rate, and resolution. Gemini~2.5 Pro accommodates approximately three hours of video within its 1M-token context window only at low frame resolution, and denser sampling depletes this budget substantially earlier. Omni-modal models further constrain the budget, as audio and video share a single context: even Qwen3.5-Omni~\cite{DBLP:journals/corr/abs-2604-15804}, with a 256K window, supports only about 400 seconds of 720p video at 1\,FPS. Tool calling has become the primary mechanism for retrieving fine-grained evidence, and existing systems fall into two paradigms. The first performs zooming within a single LMM: OmniReasoner~\cite{DBLP:journals/corr/abs-2607-19339} employs a clip tool that returns densely resampled frames from a predicted temporal span. Since this zooming is conditioned on the current query, retrieved frames cannot be reused across queries, and each query incurs an additional global-to-local pass. The second performs text-based reasoning over a broader tool set: OmniAgent~\cite{DBLP:journals/corr/abs-2512-23646} searches over multi-granularity indexes, while  Agent-Omni~\cite{DBLP:journals/corr/abs-2511-02834} and OmniRAG-Agent~\cite{DBLP:journals/corr/abs-2602-03707} coordinate planners and specialized models in a multi-turn loop. These pipelines can index a video once, but coordinating heterogeneous modules incurs higher orchestration cost and propagates errors across components.

\paragraph{Memory-enhanced Reasoning for Long Video Understanding.}
Parallel to tool-assisted workflows, memory-enhanced architectures scale long-video comprehension by storing what the model has observed. One line constructs a query-agnostic memory offline and shares it across queries: EgoRAG~\cite{DBLP:conf/cvpr/YangLGDZZWZXWOL25} builds a hierarchical memory by organizing summaries at the day, hour, and clip levels, and VideoRAG~\cite{DBLP:conf/kdd/RenXXWYH26} indexes long videos with a knowledge graph and multimodal encodings. WorldMM~\cite{DBLP:conf/cvpr/YeoKYH26} further retains visual evidence alongside episodic and semantic memories. Such stores are reusable, yet a detail omitted during construction, or an error in a summary or graph node, persists in every subsequent query. A second line maintains a query-specific working memory for questions beyond this stored scope: VideoMem~\cite{DBLP:journals/corr/abs-2512-04540} updates a global buffer along the timeline and retains information relevant to the current query, while VideoARM~\cite{DBLP:journals/corr/abs-2512-12360} records the current observation, intermediate results, and the reasoning trace in a hierarchy for one episode. Either memory follows its query, but each new query rebuilds it, through another pass over the video or another round of retrieval.
\begin{figure*}[t]
    \centering
    \includegraphics[width=1\textwidth]{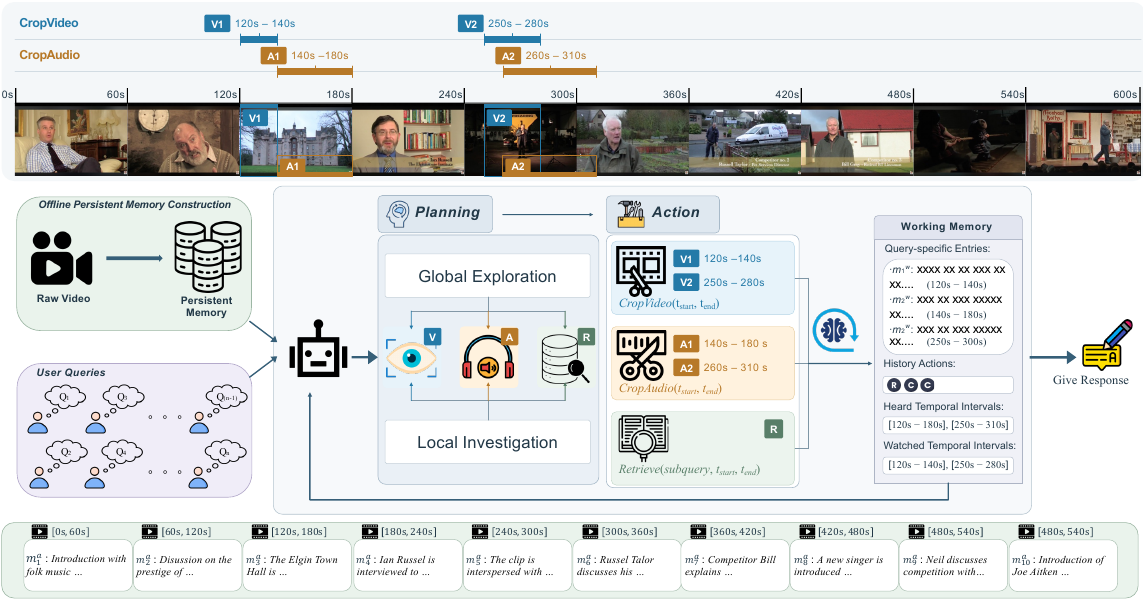}
    \vspace{-10pt}
    \caption{Overview of \textsc{ReMAVA}. The raw video is first preprocessed into a persistent memory. Given incoming user queries, the agent dynamically maintains a query-specific working memory for each query throughout multi-turn reasoning, adaptively invoking tools to perform global exploration and local investigation across the persistent memory and multimodal video/audio streams.}
    \label{fig:main}
    \vspace{-10pt}
\end{figure*}

\section{Reflective Memory-Augmented Video Agent}
\subsection{Dual-level Memory-centric Framework}
\label{subsec:conceptual_framework}
To address the scalability--reasoning trade-off in long video understanding, we adopt a decoupled memory-centric framework that separates persistent memory formation from query-time reasoning. The key idea is to move away from query-conditioned processing of the whole video and instead employ a dual-level memory architecture, consisting of a \emph{query-agnostic persistent memory} and a \emph{query-specific working memory}, as shown in Figure~\ref{fig:main}. This design provides scalable access to long videos while preserving the flexibility needed for fine-grained query answering.
\paragraph{Query-Agnostic Persistent Memory.}
Formally, a long-form video $\mathcal{V}$ is represented as a continuous stream of subclips $\{\mathcal{V}_{1}, \mathcal{V}_{2}, \dots, \mathcal{V}_{C}\}$. To support high-throughput scenarios, an LMM-based recorder $f_{\text{rec}}$ runs asynchronously in the background and converts the raw stream into a persistent memory $\mathcal{M}^{a}$. For each subclip $\mathcal{V}_c$, the recorder generates a structured narrative record
$m^{a}_c = (\mathbf{z}^{a}_c, [{\tau}^{s}_c, {\tau}^{e}_c])$,
where $\mathbf{z}^{a}_c$ denotes its textual description and $[{\tau}^{s}_c, {\tau}^{e}_c]$ denotes the corresponding temporal boundary. The resulting memory $\mathcal{M}^{a} = \{m^{a}_c\}_{c=1}^{C}$ forms a lightweight chronological index of the video and serves as the shared query-agnostic substrate for downstream reasoning.

\paragraph{Query-specific Working Memory.}
Given a query $q$, the agent dynamically maintains a working memory $\mathcal{M}^{w}$ to bridge the gap between the compressed persistent memory and the raw video stream. At each reasoning step $t$, $\mathcal{M}^w_t$ contains three components:
\begin{itemize}[leftmargin=10pt, itemindent=2pt]
\item \textbf{Query-specific Entries ($\mathcal{I}_t$):} a set of memory entries $\{m^w_j\}_{j=1}^{J}$ storing query-specific information, where each entry is represented as $m^w_j = (\mathbf{z}^w_j, [{\tau}^s_j, {\tau}^e_j])$. Unlike the generic records in $\mathcal{M}^{a}$, these entries are intrinsically specific to every incoming query.
\item \textbf{History Actions ($\mathcal{H}_t$):} a record of previous actions and their outcomes, helping the agent avoid redundant retrieval and repeated inspection.
\item \textbf{Explored Temporal Intervals ($\mathcal{T}_t$):} the union of temporal intervals that have been explored, \emph{i.e.}, $\mathcal{T}_t = \bigcup [{\tau}^s, {\tau}^e]$, indicating what parts of the video have been watched/heard.
\end{itemize}

\subsection{Agentic Reasoning with Adaptive Tool-invocation}
\label{subsec:agentic_reasoning}

To resolve complex queries without redundantly scanning the whole video, the agent conducts iterative, multi-turn reflective reasoning with its working memory $\mathcal{M}^w_t = (\mathcal{I}_t, \mathcal{H}_t, \mathcal{T}_t)$. At each step $t$, the agent dynamically invokes one of the three multimodal tools: 1) \texttt{Retrieve} (fetching textual records from persistent memory $\mathcal{M}^a$), 2) \texttt{CropVideo} (inspecting raw visual frames), and 3) \texttt{CropAudio} (listening to acoustic signals). 
Each tool invocation is adaptively executed under two complementary modes:
\begin{itemize}[leftmargin=10pt, itemindent=2pt]
    \item \textbf{Global Exploration:} When the current working memory lacks sufficient evidence, the agent explores unvisited temporal regions outside $\mathcal{T}_t$. Depending on the query focus, it autonomously executes \texttt{Retrieve} across untouched timeline spans to locate candidate event anchors, or directly invokes \texttt{CropVideo}/\texttt{CropAudio} to coarsely capture salient visual/acoustic anomalies across the broader video.
    \item \textbf{Local Investigation:} Once candidate timestamps are anchored in $\mathcal{I}_t$, the agent delves into the interior of these specific intervals to acquire fine-grained evidence. It adaptively selects the most diagnostic modality: fetching denser textual sub-records via \texttt{Retrieve}, scrutinizing subtle visual details via \texttt{CropVideo}, or deciphering spoken dialogues via \texttt{CropAudio}.
\end{itemize}
Each action subsequently updates the query-specific entries $\mathcal{I}_{t+1}$, logs the execution in $\mathcal{H}_{t+1}$, and expands the explored footprint $\mathcal{T}_{t+1} = \mathcal{T}_t \cup [\tau^s, \tau^e]$. This reflective loop balances breadth-oriented discovery and depth-oriented verification until the agent aggregates sufficient evidence to produce the final answer.


\subsection{GRPO with Proximity-aware Localization Reward}
\label{subsec:trajectory_grpo}

To teach the agent efficient navigation and precise evidence localization over lengthy videos, we optimize its policy $\pi_\theta$ using Group Relative Policy Optimization (GRPO)~\cite{DBLP:journals/corr/abs-2402-03300,DBLP:journals/corr/abs-2501-12948}. For each query $q$ and video $\mathcal{V}$, a group of $K$ candidate reasoning trajectories $\{o_k\}_{k=1}^K$ is sampled. The overall trajectory-level reward is formulated as:
\begin{equation}
    R = R_{\mathrm{ans}} + R_{\mathrm{format}} + \beta \cdot r_{\mathrm{prox}}(\mathcal{E}, \mathcal{G}, T),
\end{equation}
where $R_{\mathrm{ans}}$ denotes the answer correctness reward, $R_{\mathrm{format}}$ enforces structured tool-calling syntax, and $r_{\mathrm{prox}} \in [0, 1]$ represents our proposed \textbf{Proximity-aware Temporal Localization Reward} weighted by $\beta$.

\paragraph{Limitations of Conventional Temporal IoU.}
Standard temporal grounding evaluations commonly employ the Intersection-over-Union (\emph{i.e.}, $\mathrm{IoU}(\mathcal{E}, \mathcal{G}) = \frac{|\mathcal{E} \cap \mathcal{G}|}{|\mathcal{E} \cup \mathcal{G}|}$) between the agent's inspected timespans $\mathcal{E}$ and the ground truths $\mathcal{G}$~\cite{DBLP:journals/corr/abs-2508-20478,DBLP:journals/corr/abs-2511-20785}. However, optimizing agentic exploration with raw IoU suffers from two intrinsic limitations: 
(i) \textit{Temporal Scale Mismatch}: In long video comprehension, ground-truth events $\mathcal{G}$ are typically transient ($4$--$16s$), whereas an agent's inspection clips are usually much coarser (\emph{e.g.}, $60s$) to maintain exploration efficiency. Consequently, even with a perfect hit, the resulting IoU is inherently bounded by $|\mathcal{G}|/|\mathcal{E}| \ll 1$. Crucially, this theoretical ceiling fluctuates wildly with the duration of ground-truth events, \emph{e.g.}, capping at merely $0.07$ for a $4s$ event versus $0.80$ for a $48s$ one. This creates an inconsistent reward scale across different queries. 
(ii) \textit{Reward Sparsity}: IoU drops abruptly to zero whenever a trajectory misses the target timespan. In practice, this creates a prevalence of zero rewards across exploratory rollouts during RL training. Consequently, rollouts of vastly different qualities are rendered completely indistinguishable, undermining fine-grained steering via intra-group reward comparison in GRPO.

\paragraph{Proximity-Aware Reward Formulation.}
To overcome these issues, we design $r_{\mathrm{prox}}$, an intrinsically normalized, dense temporal reward defined over the set of temporal intervals visited by the agent $\mathcal{E} = \bigcup [\tau^s_i, \tau^e_i]$ and ground-truth spans $\mathcal{G} = \bigcup g_j$, where $g_j = [g^s_j, g^e_j]$ within a total video duration of $T$. Specifically, $r_{\mathrm{prox}}$ decomposes into a continuous proximity term $\Psi_{\mathrm{prox}}$ and a localization term $Q$:
\begin{equation}
    r_{\mathrm{prox}}(\mathcal{E}, \mathcal{G}, T) = \lambda \Psi_{\mathrm{prox}} + (1 - \lambda) Q, \quad \lambda \in [0, 1].
\end{equation}

\paragraph{Proximity Term $\Psi_{\mathrm{prox}}$.}
The proximity term provides a dense, distance-sensitive signal that guides the agent toward unvisited ground-truth evidence:
\begin{equation}
\label{eq:psi_prox}
    \Psi_{\mathrm{prox}} = \sum_j \frac{|g_j|}{|\mathcal{G}|} (1 - \rho_j)^{p \cdot \chi(\mathcal{E})}, \quad \rho_j = \min\!\left(1, \frac{d(\mathcal{E}, g_j)}{D_j}\right).
\end{equation}
Here, $d(\mathcal{E}, g_j)$ denotes the shortest temporal distance between $g_j$ and the closest clip in $\mathcal{E}$, which is $0$ whenever the agent's inspection overlaps with $g_j$. The exponent $p$ modulates distance sensitivity ($p=1$ by default). To ensure scale invariance across videos of varying lengths and ground-truth timespans, the raw temporal gap $d$ is adaptively normalized by $D_j$, termed the \textbf{\textit{reachability horizon}}:
\begin{equation}
    D_j = \max(g^s_j, \, T - g^e_j),
\end{equation}
which represents the maximum possible temporal distance to $g_j$ within the video timeline $[0, T]$. This boundary-aware normalization maps the temporal offset into a normalized deviation $\rho_j \in [0, 1]$, standardizing exploration guidance across arbitrary video lengths and timeline positions. 

While the normalized gap $\rho_j$ measures temporal proximity, relying on it alone exposes the policy to the ``scattered-crop exploit''—where an agent deploys excessive, uninformative crops across the timeline to opportunistically intersect with ground truths or trivially minimize temporal distances. To penalize such extraneous exploration, the exponent $\chi(\mathcal{E})$ in Eq.~\eqref{eq:psi_prox} is formulated as an \textbf{exploration penalty factor}:
\begin{equation}
\label{eq:exploration_penalty_factor}
    \chi(\mathcal{E}) = \min\!\left(\chi_{\max}, \;\max\!\left(1, \frac{|\mathcal{E} \setminus \mathcal{G}|}{L^*}\right)\right),
\end{equation}
where $|\mathcal{E} \setminus \mathcal{G}|$ denotes the redundant duration outside the ground truth, and $L^* = \sum_j \max(|g_j|, \delta)$ represents the allowable exploration budget calibrated with a per-event margin $\delta$. Because navigating long videos naturally necessitates surrounding temporal context to verify causal clues, strictly penalizing any deviation beyond the exact boundary would be overly restrictive. We thus introduce a per-event exploration margin $\delta$ (\emph{e.g.}, $60\,\mathrm{s}$) into $L^*$, activating exploration penalties only when the agent's inspection footprint exceeds this allowable tolerance threshold. By applying $p\cdot\chi(\mathcal{E})$ as an exponent, this shaping dynamically steepens the proximity curve—severely deflating the reward for over-exploratory trajectories while maintaining a strictly smooth gradient signal across the video timeline.

\paragraph{Localization Term $Q$.}
While $\Psi_{\mathrm{prox}}$ provides directional guidance, the localization term $Q$ complements it by enforcing rigorous target coverage and penalizing exhaustive brute-force cropping:
\begin{equation}
    Q = \mathrm{Rec} \cdot \min\!\left(1, \frac{L^*}{|\mathcal{E}|}\right), \quad \mathrm{Rec} = \frac{|\mathcal{E} \cap \mathcal{G}|}{|\mathcal{G}|}.
\end{equation}
Specifically, $\mathrm{Rec}$ evaluates the temporal coverage of the ground-truth evidence, while the ratio $\min(1, L^*/|\mathcal{E}|)$ strictly penalizes over-exploration once the total inspected duration $|\mathcal{E}|$ exceeds the allowance $L^*$. Together, $\Psi_{\mathrm{prox}}$ and $Q$ provide a balanced reward structure that drives the agent toward exhaustive evidence recall without superfluous inspection, where the maximum reward $r_{\mathrm{prox}} = 1$ is attained if and only if $\mathcal{G} \subseteq \mathcal{E}$ and $|\mathcal{E}| \le L^*$.


\subsection{Training Data Construction}
\label{subsec:data_construction}
We adopt a two-stage training paradigm comprising supervised fine-tuning (SFT) followed by reinforcement learning (RL). The SFT stage employs imitation learning to equip the agent with the fundamental interaction format and tool-use capabilities required by our dual-memory framework, while the subsequent RL stage facilitates reward-driven policy optimization for advanced reflective reasoning. For both SFT and RL stages, training data are synthesized via automated procedures and rigorously filtered using videos and question-answer pairs sourced from \emph{Seeker}~\cite{DBLP:journals/corr/abs-2601-23224}.
\vspace{-5pt}

\paragraph{Query-Agnostic Memory Initialization.}
For each video, we first initialize its query-agnostic persistent memory $\mathcal{M}^{a}$ using Gemini-2.5-pro as the offline recorder, which converts the continuous video stream into the structured, temporally bounded narrative records defined in Section~\ref{subsec:conceptual_framework}. 
\vspace{-5pt}

\paragraph{SFT and RL Data Curation.}
Based on the pre-built $\mathcal{M}^{a}$, we synthesize high-quality multi-turn interaction trajectory to construct the imitation-learning data tailored to our agentic framework. Specifically, given a query $q$ from \emph{Seeker}, we prompt Gemini-3-flash to execute the reflective operational logic detailed in Section~\ref{subsec:agentic_reasoning} to generate the interaction trace. During the process, we first filter out the trajectories that lead to incorrect answer. Meanwhile, we find that the model sometimes coincidentally reaches correct conclusion out of invalid intermediate reasoning or rashly concluding that the question is unresolvable. For example, the model might guess the correct answer without initiating necessary video verification. Therefore, we further perform data filtering to only retain those trajectories that ultimately provide correct answers through valid intermediate reasoning, yielding totally $5,321$ trajectories with $42,740$ intermediate steps. These retained samples explicitly demonstrate our core architectural behaviors: directed semantic search over $\mathcal{M}^a$, selectively revisiting subclips in $\mathcal{V}$ for fine-grained verification, and dynamically maintaining the working memory $\mathcal{M}^w_t$ before outputting the final response. For RL data, we randomly sample a subset of $5,566$ QA pairs outsides the SFT data along with corresponding videos and their pre-built persistent memory.
\vspace{-5pt}

\section{Experiments}
\subsection{Implementation Details}
To handle videos with audio tracks, we initialize our models with Qwen2.5-Omni-3B and Qwen2.5-Omni-7B~\cite{DBLP:journals/corr/abs-2503-20215}. 
Following Section~\ref{subsec:data_construction}, the training process consists of two stages: SFT and RL. During the SFT stage, the model is trained on multi-step trajectories to learn the basic interaction format. For steps containing video inputs, we crop temporal segments of up to 90 seconds from the original videos. To fit the context limit of the base model ($32,768$ tokens), we uniformly sample $128$ frames from each segment and set the audio sampling rate to $16,000$~Hz. For optimization, we use a learning rate of $2 \times 10^{-5}$ and a global batch size of 32. During subsequent RL, we set the group size to $8$ (i.e., sampling 8 trajectories per prompt), with the learning rate and global batch size being $1 \times 10^{-6}$ and $64$, respectively.

%
%
%

\providecommand{\tbd}{--}
\providecommand{\figph}[2]{
  \setlength{\fboxsep}{0pt}%
  \fbox{\begin{minipage}[c][#1\linewidth][c]{\dimexpr\linewidth-2\fboxrule\relax}%
    \centering\footnotesize\ttfamily [PLACEHOLDER] #2%
  \end{minipage}}%
}

\subsection{Evaluation Benchmarks}
\label{subsec:experimental_setup}
Previous video understanding benchmarks primarily focused on assessing LMMs on their visual capabilities, largely neglecting audio modality~\cite{DBLP:conf/nips/WuLCL24}. In this work, we evaluate our method on recent long-video benchmarks that mandate complex, synergistic audio-visual understanding: OmniVideoBench~\cite{DBLP:journals/corr/abs-2510-10689}, Video-Holmes~\cite{DBLP:journals/corr/abs-2505-21374}, Video-MME-v2~\cite{DBLP:journals/corr/abs-2604-05015} and LVOmnibench~\cite{DBLP:journals/corr/abs-2603-19217}. These benchmarks present significantly higher challenges for LMMs, demanding synergistic omni-modal comprehension (\emph{i.e.}, the unified understanding of vision, audio, and text) over long videos.

\begin{table*}[t]
\centering
\caption{Main results in term of QA accuracy (\%) on four benchmarks. The ``\textit{PM}'' and ``\textit{WM}'' distinguish whether the corresponding method is equipped with a persistent memory and a working memory, respectively. The ``\textit{UM}'' indicates the adoption of a unified-model architecture. Methods are grouped by paradigm (non-agentic vs. agentic) and backbone scale. The best scores in each dataset are \textbf{bolded}.}
\vspace{-5pt}
\label{tab:overall_results}
\small
\setlength{\tabcolsep}{4pt}
\resizebox{\textwidth}{!}{%
\begin{tabular}{lcccccccc}
\toprule
Method & \it PM & \it WM & \it UM & OmniVideoBench & Video-Holmes & Video-MME v2 & LVOmniBench & AVG \\
\midrule
\rowcolor{gray!20}
\multicolumn{9}{l}{\emph{Non-agentic Methods}} \\
\hdashline
\rowcolor{white}
{Qwen2.5-Omni-3B} & \texttimes & \texttimes & \checkmark & 23.3 & 22.7 & 14.2 & 24.1 & 21.1 \\
{Qwen2.5-Omni-7B} & \texttimes & \texttimes & \checkmark & 26.1 & 27.2 & 18.5 & 26.3 & 24.5 \\
{Qwen3-Omni-30B-A3B} & \texttimes & \texttimes & \checkmark & 28.4 & \textbf{40.6} & 24.8 & 33.4 & 31.8 \\
\midrule
\rowcolor{gray!20}
\multicolumn{9}{l}{\emph{Agentic Methods (Qwen2.5-Omni-3B)}} \\
\hdashline
\rowcolor{white}
Agent-Omni        & \texttimes & \checkmark & \texttimes & 31.7 & 26.3 & 17.7 & 22.8 & 24.6 \\
VideoARM          & \checkmark & \checkmark & \texttimes & 25.2 & 21.3 & 14.7 & 24.6 & 21.5 \\
OmniRAG-Agent     & \checkmark & \texttimes & \checkmark & 28.2 & 31.5 & 24.4 & 27.1 & 27.8 \\
OmniReasoner      & \texttimes & \texttimes & \checkmark & 28.6 & 33.0 & 19.1 & 26.7 & 26.9 \\
OmniAgent         & \texttimes & \checkmark & \texttimes & 30.0 & 31.7 & 20.0 & 28.0 & 27.4 \\
\textbf{\textsc{ReMAVA}-sft (ours)} & \checkmark & \checkmark & \checkmark & 30.7 & 32.1 & 26.5 & 28.9 & 29.6 \\
\textbf{\textsc{ReMAVA}-rl (ours)} & \checkmark & \checkmark & \checkmark & 32.3 & 35.3 & 28.5 & 32.6 & 32.2 \\
\midrule
\rowcolor{gray!20}
\multicolumn{9}{l}{\emph{Agentic Methods (Qwen2.5-Omni-7B)}} \\
\hdashline
\rowcolor{white}
Agent-Omni        & \texttimes & \checkmark & \texttimes & 31.8 & 31.9 & 24.0 & 30.5 & 29.6 \\
VideoARM          & \checkmark & \checkmark & \texttimes & 27.5 & 30.6 & 18.4 & 27.6 & 26.0 \\
OmniRAG-Agent     & \checkmark & \texttimes & \checkmark & 30.8 & 35.6 & 24.7 & 30.0 & 30.3 \\
OmniReasoner      & \texttimes & \texttimes & \checkmark & 31.5 & 36.9 & 20.1 & 31.3 & 29.9 \\
OmniAgent         & \texttimes & \checkmark & \texttimes & 33.4 & 36.7 & 22.6 & 28.4 & 30.3 \\
\textbf{\textsc{ReMAVA}-sft (ours)} & \checkmark & \checkmark & \checkmark & 32.1 & 35.1 & 27.5 & 35.2 & 32.5 \\
\textbf{\textsc{ReMAVA}-rl (ours)} & \checkmark & \checkmark & \checkmark & \textbf{34.2} & 39.2 & \textbf{30.7} & \textbf{37.4} & \textbf{35.4} \\
\bottomrule
\end{tabular}}
\vspace{-8pt}
\end{table*}

\subsection{Overall Results}
To comprehensively validate the effectiveness of our proposed method, we report the overall results across four challenging benchmarks in Table~\ref{tab:overall_results}. The evaluated baselines are categorized into: 1) \textbf{\textit{Non-agentic}} methods, which feed the entire raw video directly into an LMM to generate responses in a single pass without tool invocation; and 2) \textbf{\textit{Agentic}} methods, which leverage LMM-based agents capable of calling diverse tools and executing iterative reasoning in an interactive manner. To provide a finer-grained comparison, we further annotate these baselines across three architectural dimensions: the presence of a query-agnostic persistent memory (\textit{\textbf{PM}}), the utilization of a query-specific working memory (\textit{\textbf{WM}}), and the adoption of a unified-model (\textit{\textbf{UM}}) architecture. Following standard practices, we report multiple-choice QA accuracy across all benchmarks.
\vspace{-3pt}

It can be observed that \textsc{ReMAVA} consistently outperforms both non-agentic models and competitive agentic baselines across all benchmarks under both 3B and 7B backbones. Non-agentic models struggle notably, as directly ingesting lengthy streams forces aggressive temporal downsampling that omits transient visual-audio evidence (yielding an average of only 24.5\% on 7B). Meanwhile, existing agentic baselines exhibit clear performance ceilings due to either fragmented cross-model pipelines or a lack of unified multimodal perception. In contrast, by leveraging a reusable persistent memory with dynamic working memory inside a unified omni-modal architecture, \textsc{ReMAVA-rl} (7B) achieves a leading 35.4\% average accuracy, markedly outperforming the best agentic baseline (30.3\%) and even surpassing the 30B non-agentic model (31.8\%), with prominent leads on long-form video benchmarks like LVOmniBench (37.4\% vs.\ 28.4\%). Furthermore, comparing the two training stages highlights the benefit of reinforcement learning: \textsc{ReMAVA-rl} consistently improves upon \textsc{ReMAVA-sft} across all benchmarks (e.g., +2.6\% and +2.9\% average gains under 3B and 7B scales), confirming that policy optimization under our Proximity-aware Temporal Localization Reward successfully promotes reflective exploration that pinpoints critical evidence.


\section{Ablation Study}
\label{sec:ablation}
In this section, we conduct ablation studies to investigate the effect of our proposed architecture and reward design. Specifically, we randomly sample 300 queries from each benchmark as the subsets used for deeper analysis. Unless otherwise specified, all subsequent experiments are conducted on the subsets using Qwen2.5-Omni-7B backbone.

\subsection{Architectural Dissection}
\label{subsec:ablation_memory}
We first evaluate the necessity of our dual-level memory architecture, as detailed in Table~\ref{tab:ablation_memory}. The persistent memory $\mathcal{M}^a$ establishes a query-agnostic chronological index over the entire video. Ablating $\mathcal{M}^a$ deprives the agent of global temporal anchors for deciding where to look, which incurs a sharp accuracy drop across benchmarks (e.g., -11.9\% on OmniVideo and -9.0\% on Holmes). 
Meanwhile, the working memory $\mathcal{M}^w$ dynamically tracks exploration footprints and accumulates intermediate query-specific clues across reasoning turns. Removing $\mathcal{M}^w$ leaves the agent memoryless and unable to retain cross-step findings. It is forced to infer the final response relying solely on the observation at the final step, which leads to severe performance degradation on queries demanding multi-hop verification and fine-grained multimodal reasoning (e.g., dropping to 18.7\% on MME-v2 and 30.0\% on LVOmni).

\begin{table}[t]
\centering
\caption{Architecture ablation of the dual-level memory on the used benchmark subsets.}
\vspace{-5pt}
\label{tab:ablation_memory}
\resizebox{\linewidth}{!}{%
\setlength{\tabcolsep}{3pt}
\begin{tabular}{lcccc}
\toprule
Configuration & OmniVideo & Holmes & MME-v2 & LVOmni \\
\midrule
\textbf{\textsc{ReMAVA} (Full)} & \textbf{35.2} & \textbf{41.7} & \textbf{27.0} & \textbf{38.3} \\
\midrule
~~\emph{w/o.} \emph{PM} ($\mathcal{M}^a$) & 23.3 & 32.7 & 22.3 & 36.7 \\
~~\emph{w/o.} \emph{WM} ($\mathcal{M}^w$) & 27.8 & 37.3 & 18.7 & 30.0 \\
\bottomrule
\end{tabular}%
}
\vspace{-15pt}
\end{table}

\subsection{Reward Formulation: Dissecting \texorpdfstring{$r_{\mathrm{prox}}$}{r\_prox}}
\label{subsec:ablation_reward}
In Table~\ref{tab:ablation_reward}, we evaluate reward variants on OmniVideoBench, the only benchmark among our evaluated datasets that provides golden timespans for ground-truth coverage assessment. Following the allowable budget $L^* = \sum_j \max(|g_j|, \delta)$, we set $\delta = 60\,\mathrm{s}$ across all experiments. Grounding accuracy is evaluated via $\text{mIoU}_\delta$, and exploration overhead is quantified by the normalized redundancy ratio $|\mathcal{E} \setminus \mathcal{G}| / L^*$ corresponding to $\chi(\mathcal{E})$ in \eqref{eq:exploration_penalty_factor}.
\vspace{-5pt}

\paragraph{Continuous Proximity vs. Rigid Temporal IoU.}
The continuous proximity term $\Psi_{\mathrm{prox}}$ is designed to provide dense, distance-sensitive guidance that steers the policy toward target timespans even during initial unanchored exploration. As evidenced in Table~\ref{tab:ablation_reward}, substituting $\Psi_{\mathrm{prox}}$ with conventional temporal IoU severely impairs grounding accuracy ($\text{mIoU}_\delta$ drops to $31.0\%$) and overall QA performance ($39.7\% \to 30.7\%$). Because transient ground-truth intervals rarely align with coarser exploratory inspection clips, raw IoU more frequently yields all-zero rewards for rollouts that miss the target, failing to provide discriminative relative advantage estimates within GRPO groups. In contrast, $\Psi_{\mathrm{prox}}$ maintains smooth, non-vanishing gradients across the entire timeline, reliably directing the agent toward ground-truth timespans.
\vspace{-5pt}

\paragraph{Role of Reachability Horizon ($D_j$).}
The reachability horizon $D_j = \max(g_j^s, T - g_j^e)$ serves as an adaptive boundary normalizer to ensure scale invariance across videos of arbitrary durations and event positions. Replacing $D_j$ with the static total duration $T$ noticeably degrades grounding precision ($\text{mIoU}_\delta$ drops to $31.0\%$) and QA accuracy ($32.3\%$). Without reachability normalization, the normalized distance metric becomes biased toward central timestamps and varies unpredictably across long and short videos, which destabilizes policy updates and leads to inconsistent temporal convergence.
\vspace{-5pt}

\paragraph{Role of Localization Term ($Q$).}
The localization term $Q$ complements continuous proximity by enforcing exhaustive target coverage and providing an explicit incentive for decisive termination. As presented in Table~\ref{tab:ablation_reward}, removing $Q$ increases average reasoning turns from $5.48$ to $5.71$ and escalates over-exploration to $1.75$, accompanied by drops in both $\text{mIoU}_\delta$ ($32.0\%$) and QA accuracy ($31.8\%$). Mechanistically, proximity guidance alone rewards nearing the target, but provides no marginal return for fully covering it. Without $Q$, the agent easily wanders aimlessly around the target vicinity without definitive convergence, resulting in indecisive multi-turn drifting. Incorporating $Q$ curtails redundant interaction steps and yields the best trade-off between localization precision and exploration cost.

\begin{table}[t]
\centering
\caption{Ablation of temporal reward under GRPO. Ground-truth coverage is evaluated via Margin-calibrated Mean Temporal IoU ($\text{mIoU}_{60}$). Exploration efficiency and overhead are quantified by average reasoning turns per query and the normalized redundant exploration ratio $|\mathcal{E} \setminus \mathcal{G}|/L^*$.}
\vspace{-5pt}
\label{tab:ablation_reward}
\resizebox{\linewidth}{!}{%
\setlength{\tabcolsep}{4.5pt}
\begin{tabular}{lcccc}
\toprule
Reward Formulation & Acc(\%) & $\text{mIoU}_{60}$ & Avg. Turns & Over-Explor. \\
\midrule
SFT Baseline (No RL) & 28.4 & 0.29 & 5.54 & 1.22 \\
\midrule
\multicolumn{5}{l}{\textit{Alternative Temporal Rewards}} \\
~~\emph{w/.} Hard Temporal IoU & 30.7 & 0.31 & 5.14 & 1.56 \\
\midrule
\multicolumn{5}{l}{\textit{Dissecting Proximity-aware Reward ($r_{\mathrm{prox}}$)}} \\
~~\emph{w/o.} Reachability Horizon ($D_j$) & 32.3 & 0.31 & 5.46 & 1.27 \\
~~\emph{w/o.} Localization Term ($Q$) & 31.8 & 0.32 & 5.71 & 1.75 \\
\midrule
\textbf{Full Reward ($r_{\mathrm{prox}}$)} & 39.7 & 0.34 & 5.48 & 1.13 \\
\bottomrule
\end{tabular}%
}
\vspace{-5pt}
\end{table}

\begin{table}[t]
\centering
\caption{Multimodal tool ablation on the subset of
VideoHolmes. We report accuracy (\%) on visual-reliant (Visual,
audio-reliant (Audio), and audio-visual co-dependent (AV Co-dep).}
\vspace{-5pt}
\label{tab:ablation_tools}
\resizebox{\linewidth}{!}{%
\setlength{\tabcolsep}{4pt}%
\begin{tabular}{lcccc}
\toprule
Tool Configuration & Visual & Audio & AV Co-dep. & Overall \\
\midrule
\emph{w/o.} \texttt{CropVideo} & 24.7 & 50.0 & 34.3 & 29.7 \\
\emph{w/o.} \texttt{CropAudio} & 39.2 & 25.0 & 39.6 & 39.0 \\
\midrule
\textbf{Omni-Modal (\textsc{ReMAVA})} & 39.9 & 50.0 & 43.3 & 41.7 \\
\bottomrule
\end{tabular}%
}
\vspace{-10pt}
\end{table}

\subsection{Modality and Tool Effectiveness}
\label{subsec:ablation_tools}

Central to our framework is the unified model architecture, which natively supports adaptive multimodal tool calling across both visual and acoustic streams. Unlike concurrent long-video agents that either neglect auditory signals or coordinate disparate external tools via text-based pipelines, \textsc{ReMAVA} directly invokes \texttt{CropVideo} and \texttt{CropAudio} within a single multimodal backbone. 
To evaluate the effectiveness of multimodal tool invocation under different modal demands, we sample a subset of queries from the evaluation benchmarks and manually categorize them into three splits based on their modal dependency: \textit{Visual-reliant}, \textit{Audio-reliant}, and \textit{Audio-Visual (AV) Co-dependent}.

Table~\ref{tab:ablation_tools} shows that disabling \texttt{CropVideo}
causes severe drops on visual-reliant queries (from 39.9\% to 24.7\%) and
AV co-dependent queries (from 43.3\% to 34.3\%), highlighting the necessity of targeted visual inspection.
The impact of \texttt{CropAudio} is more concentrated: without it,
accuracy on audio-reliant queries plummets from 50.0\% to 25.0\%, while
visual-reliant accuracy remains largely unaffected (39.2\% vs.\ 39.9\%).
Notably, for AV co-dependent queries, removing \texttt{CropAudio} incurs a smaller decline (from 43.3\% to 39.6\%), as \texttt{CropVideo} still inherently preserves synchronized audio tracks. 


\begin{table}[t]
\centering
\caption{Robustness to persistent memory configurations. Accuracy (\%) is reported on the previously used benchmark subsets.}
\vspace{-5pt}
\label{tab:analysis_robustness}
\resizebox{\linewidth}{!}{%
\setlength{\tabcolsep}{4.5pt}%
\begin{tabular}{lcccc}
\toprule
Method & OmniVideo & Holmes & MME-v2 & LVOmni \\
\midrule
\multicolumn{5}{l}{\texttt{Gemini-2.5-Pro} (Default)} \\
\quad Agent-Omni             & 19.9 & 38.6 & 29.0 & 25.0 \\
\quad OmniAgent             & 21.0 & 29.0 & 14.0 & 19.1 \\
\quad \textsc{ReMAVA}       & 35.2 & 41.7 & 27.0 & 38.3 \\
\midrule
\multicolumn{5}{l}{\texttt{Gemini-2.5-Pro} (50\% masked)} \\
\quad Agent-Omni             & 18.3 & 36.7 & 28.3 & 25.3 \\
\quad OmniAgent             & 18.8 & 28.7 & 16.0 & 19.4 \\
\quad \textsc{ReMAVA}       & 34.0 & 36.7 & 29.0 & 39.3 \\
\midrule
\multicolumn{5}{l}{\texttt{Qwen3.8-Omni-Flash}} \\
\quad Agent-Omni             & 21.6 & 29.7 & 28.3 & 28.9 \\
\quad OmniAgent             & 20.5 & 25.0 & 18.0 & 22.8 \\
\quad \textsc{ReMAVA}       & 33.0 & 36.7 & 25.3 & 40.5 \\
\bottomrule
\end{tabular}%
}
\vspace{-10pt}
\end{table}

\section{Analysis and Discussion}
\label{sec:analysis}

\subsection{Robustness to Persistent Memory}
\label{subsec:analysis_robustness}
In our framework, the query-agnostic persistent memory $\mathcal{M}^a$ serves as the offline-built chronological anchor for subsequent online reasoning. Thanks to its reflective reasoning loop and on-demand multimodal tool verification, \textsc{ReMAVA} is designed to remain robust even when the quality of $\mathcal{M}^a$ fluctuates. To examine this resilience, for a fair comparison, we also provide $\mathcal{M}^a$ as auxiliary context to baselines lacking native persistent memory (\emph{i.e.}, Agent-Omni). To examine this resilience against competitive agentic baselines, we evaluate systems under two challenging memory configurations: 1) severe information corruption by randomly masking $50\%$ of the generated persistent memory, and 2) switching the recorder backbone to the lightweight open-source model \texttt{Qwen3.8-Omni-Flash}~\cite{DBLP:journals/corr/abs-2609-25611}.

As shown in Table~\ref{tab:analysis_robustness}, \textsc{ReMAVA} consistently outperforms the baselines by a clear margin across all settings. Crucially, these results show that our framework does not over-rely on specific high-end proprietary persistent memory recorder. While compared systems (\emph{i.e.}, Agent-Omni and OmniAgent) struggle across all configurations, \textsc{ReMAVA} maintains stable, high accuracy even with half of the persistent memory masked (e.g., retaining 34.0\% on OmniVideo and 39.3\% on LVOmni) or when paired with an open-source recorder (reaching 40.5\% on LVOmni, compared to 28.9\% and 22.8\% for the two baselines). When the pre-indexed textual persistent memory is incomplete, the reflective reasoning loop adaptively compensates by calling \texttt{CropVideo} and \texttt{CropAudio} to inspect the raw audio-visual content directly. This demonstrates that \textsc{ReMAVA} uses the persistent memory as a coarse temporal guide rather than a rigid source of truth, making its overall performance largely resilient to recorder variations.

\begin{table}[t]
\centering
\caption{Online efficiency in video question answering. We report
QA accuracy, multimodal input tokens per query, and mean response
latency per query. }
\vspace{-5pt}
\label{tab:efficiency}
\setlength{\tabcolsep}{4.5pt}
\resizebox{\linewidth}{!}{%
\begin{tabular}{lccc}
\toprule
Model & QA Acc (\%) & MM Tokens ($\times 10^3$) $\downarrow$ & Latency (s) $\downarrow$ \\
\midrule
Agent-Omni              & 23.0          & 414.5          & 214.4    \\
OmniAgent               & 25.2          & 31.5          & 109.9    \\
\textbf{\textsc{ReMAVA}} & \textbf{35.3} & \textbf{30.8} & 205.4 \\
\bottomrule
\end{tabular}%
}
\vspace{-10pt}
\end{table}

\subsection{System Efficiency}
\label{subsec:analysis_efficiency}
As emphasized in Section~\ref{sec:intro}, a critical bottleneck of agentic systems in high-throughput video serving is the redundant re-encoding of visual-audio streams across massive concurrent queries. Under our framework, the query-agnostic persistent memory $\mathcal{M}^a$ is established once per video as a one-time precomputation cost $C_{\text{offline}}$, while each incoming query incurs only fine-grained, localized inspection with an online footprint $C_{\text{online}}$. Thus, when serving $N$ concurrent requests over the same video, the amortized operational cost (in tokens or latency) per query is formulated as:
\vspace{-2pt}
\begin{equation}
    \bar{C}(N) = \frac{C_{\text{offline}}}{N} + C_{\text{online}}.
\end{equation}
\vspace{-10pt}

Table~\ref{tab:efficiency} compares efficiency against competitive agentic baselines. While all systems operate within a comparable latency scale, they exhibit distinct trade-offs. Lacking reusable memory, Agent-Omni incurs an excessive token footprint ($414.5\times 10^3$). OmniAgent uses fewer tokens ($31.5\times 10^3$) with faster response ($109.5$\,s), but its unguided search leads to poor accuracy ($25.2\%$). In contrast, \textsc{ReMAVA} achieves superior accuracy ($35.3\%$) with the fewest multimodal tokens ($30.8\times 10^3$) at a practical latency of $205.4$\,s. As concurrency scales ($N > 1$), baseline costs grow linearly, whereas \textsc{ReMAVA}'s amortized cost $\bar{C}(N)$ rapidly converges toward $C_{\text{online}}$.

\section{Conclusion}
In this work, we propose \textsc{ReMAVA}, an end-to-end memory-augmented agentic framework for long video comprehension that natively unifies visual and acoustic reasoning within a unified model architecture. By employing a query-agnostic persistent memory and a query-specific working memory, \textsc{ReMAVA} effectively resolves the trade-off between perception efficiency and fine-grained localization in high-throughput scenarios. Furthermore, we design a proximity-aware temporal localization reward under GRPO training, providing dense, scale-invariant guidance. Extensive experiments across four challenging long video benchmarks validate the effectiveness of our framework.

\section*{LLM Usage Statement}
Large Language Models (LLMs) were utilized in this work for language polishing, code refactoring, and generating synthetic trajectories for model training. Crucially, LLMs were not used for drafting the Related Work section, compiling or modifying references, or creating any figures and visualizations, all of which were executed manually by the authors. The authors have reviewed and verified all content and assume full responsibility for the entire manuscript, code, and data.

{
    \small
    \bibliographystyle{ieeenat_fullname}
    \bibliography{main}
}


\end{document}